\documentclass[conference]{IEEEtran}
\usepackage{iftex}
\ifPDFTeX
  \usepackage{times}
\else
  \usepackage{fontspec}
  \IfFontExistsTF{TeX Gyre Termes}{\setmainfont{TeX Gyre Termes}}{}
  \IfFontExistsTF{TeX Gyre Cursor}{\setmonofont{TeX Gyre Cursor}[Scale=0.88]}{}
\fi

\usepackage[numbers,sort&compress]{natbib}
\usepackage{amsmath,amssymb}
\usepackage{booktabs}
\usepackage{array}
\usepackage{tabularx}
\usepackage{graphicx}
\usepackage[htt]{hyphenat}
\usepackage{microtype}
\usepackage[hidelinks,bookmarks=true]{hyperref}
\hypersetup{
  pdfauthor={Anonymous},
  pdftitle={Beyond Force History: Coupled Force-Displacement Dynamics and Active Disambiguation in Contact-Rich VLAs},
  pdfsubject={Robotics: Science and Systems},
  pdfkeywords={Contact-Rich Manipulation; Vision-Language-Action Models; Force-Displacement Dynamics; Active Contact Disambiguation}
}

\newcommand{\fdx}{\ensuremath{F\text{--}\Delta x}}
\newcolumntype{C}{>{\centering\arraybackslash}X}
\newcolumntype{Y}{>{\raggedright\arraybackslash}X}
\begin{document}

\title{Beyond Force History: Coupled Force–Displacement Encoding and Active Probing for Contact-Rich VLAs}

\author{Xuyu Fan, Jiaqi Fan, Jiarui Zhang, Xu Li, and Yili Fu}

\maketitle
\thispagestyle{empty}

\begin{abstract}
Robots rely on force feedback to guide manipulation when contact is difficult to see. Yet policies that interpret force history in isolation can miss how the end effector actually moves under load. In some tasks, the initial buildup of resistance and a mechanical jam at the end of travel produce nearly identical force trajectories over a short interval, even though they call for opposite actions. Consider a robot pressing a button. If it releases as resistance builds just before the click, the press remains incomplete. If it keeps pushing when the button is jammed, it risks damaging the mechanism.

To address this, we develop a vision-language-action (VLA) policy that relates the force a robot feels to the motion it achieves. Starting at contact onset, the policy jointly encodes wrist force and torque with measured end-effector displacement in its first temporal layer, preserving how load and motion evolve together. For contact regimes where passive observations remain ambiguous, the controller triggers a brief, task-specific probe via observable contact rules, such as unloading and reloading along the contact axis. It stores the resulting response in memory so that the policy can use it even after the probe has left the observation window.

We evaluate the policy on five simulated manipulation tasks and analyze held-out trajectories from a Flexiv robot. In simulated wiping, first-layer coupling increases the fraction of time within the target force range by over 41 percentage points on both in-distribution and out-of-distribution tests compared with matched separate encoders. On the Flexiv trajectories, coupled pretraining reduces five-step displacement prediction MSE by 48.7\% relative to force-only pretraining. When a simulated button is jammed beyond recovery, the policy with active probing and memory achieves a qualified safe exit in 73.3\% of trials, compared with 35.6\% for its passive counterpart. Code and models will be released to facilitate future work. https://github.com/fanxuyu02/CoFD
\end{abstract}

\IEEEpeerreviewmaketitle

\section{Introduction}
\label{sec:intro}

In everyday contact tasks such as pressing an unfamiliar switch, mating an occluded connector, depressing a pump dispenser, or wiping an uneven surface, humans frequently operate without direct visual guidance. Rather than deciding solely from how large the force feels at their fingertips, they instinctively sense \emph{whether applied effort actually translates into physical displacement}. Robotic contact policies face the same physical constraint because robust control cannot rely on contact force history alone without coupling it to actual displacement. Across contact-rich interactions, physical contact typically traverses three mechanical regimes, namely (i) \textbf{initial resistance buildup} with rising force $F \uparrow$ and negligible motion $\Delta x_{\text{actual}} \approx 0$ while overcoming preload, static friction, or a detent, (ii) \textbf{compliant yielding} as effort converts into effective displacement $\Delta x_{\text{actual}} \uparrow$ or sliding, and (iii) \textbf{terminal obstruction} where force climbs again with stalled motion $\Delta x_{\text{actual}} \approx 0$ against a rigid stop, rim hang-up, or mechanical jam where further pushing risks overload. Although not every interaction follows this progression strictly, initial resistance buildup and terminal jamming produce near-isomorphic short-horizon force histories while demanding opposite control decisions between continuing to push and immediate safe unloading. From a contact-mechanics perspective, contact force is not an independently decodable environmental state, but the dynamic response of a physical system to actual displacement. Force history alone can therefore leave the appropriate action ambiguous.

\begin{figure}[t]
  \centering
  \includegraphics[width=0.8\columnwidth]{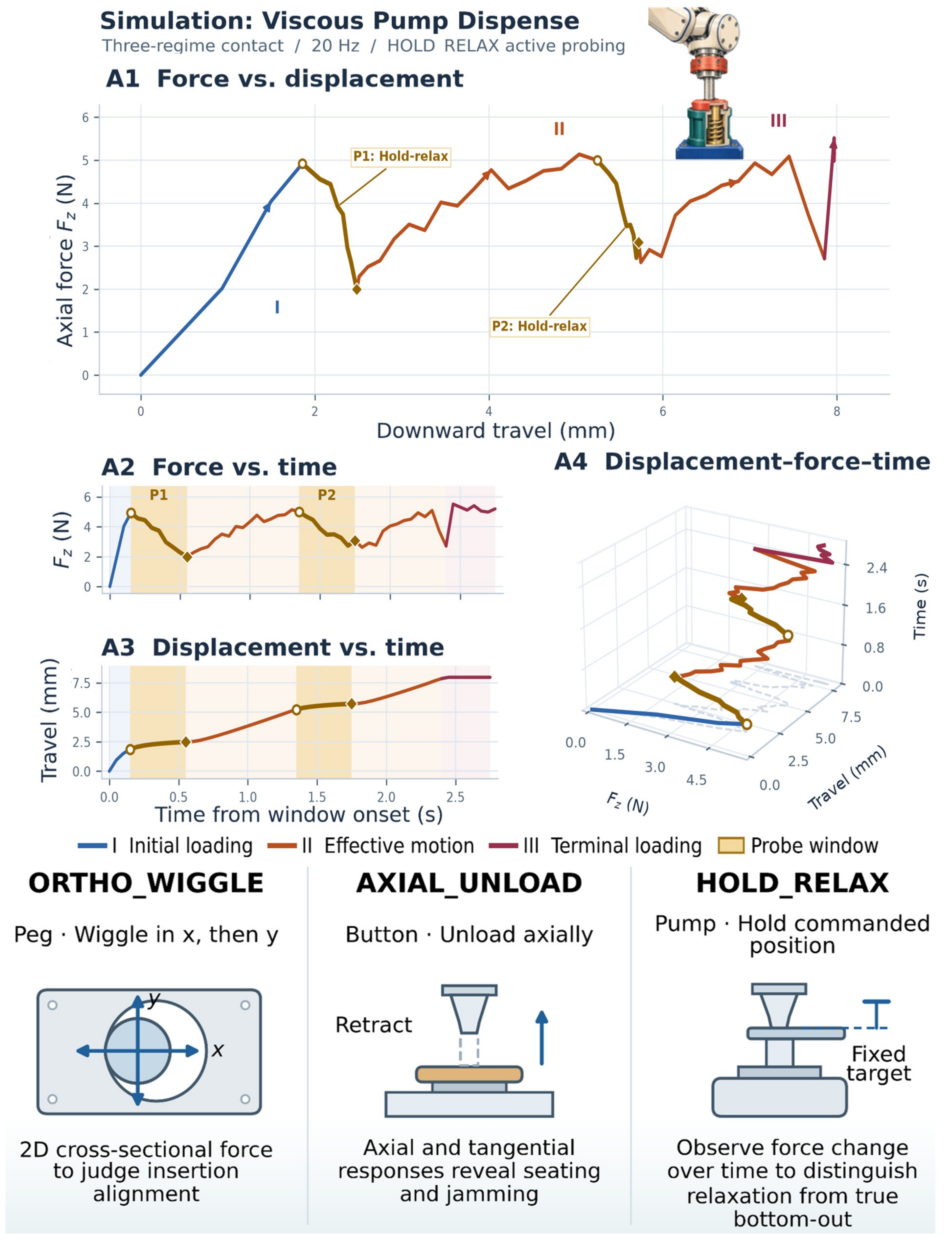}
  \vspace{-4pt}
  \caption{Three-regime contact dynamics and active primitives. \textbf{Top} shows a Pump HOLD\_RELAX trajectory across force--displacement \textbf{(A1)}, time \textbf{(A2)}--\textbf{(A3)}, and 3D \textbf{(A4)} views with initial loading \textbf{(I)}, effective motion \textbf{(II)}, terminal loading \textbf{(III)}, and probes \textbf{(P1)} and \textbf{(P2)}. \textbf{Bottom} illustrates ORTHO\_WIGGLE, AXIAL\_UNLOAD, and HOLD\_RELAX resolving alignment, jamming, and viscous ambiguity.}
  \label{fig:overview}
  \vspace{-4pt}
\end{figure}

Recent force-aware vision-language-action policies use wrist force measurements to guide action generation~\cite{yu2025forcevla,li2026forcevla2}. These advances leave open how a policy should represent the motion produced under load. Under a hard constraint, a controller can continue to command forward motion even as the end effector stalls and the contact load rises. Even when force and pose histories are both available, encoding them separately can obscure which change in force accompanied which movement. A further difficulty arises when two contact states respond similarly throughout the observed motion. In that case, continuing the same action may yield little additional information about how to proceed.

To address this, we propose a framework that progresses from representing contact dynamics to actively probing them when passive observations remain ambiguous. At the policy input, we couple wrist wrench with stepwise and post-contact displacement from the first temporal layer, preserving how load and motion co-evolve. Where passive contact histories remain ambiguous under sustained load, an outer controller initiates a brief, task-specific probe via observable force or contact rules (Fig.~\ref{fig:overview}) and stores the response in persistent memory for subsequent decisions. We ask when motion achieved under load helps a policy distinguish contacts calling for different actions; when ambiguity persists, does a brief probe reveal a useful difference, and does the policy use it to continue, correct its motion, or stop?

Our contributions are threefold:
\begin{enumerate}
  \item Anchored at contact onset, we introduce measured stepwise and net displacement alongside wrist wrench so the policy perceives contact dynamics rather than isolated load. Jointly encoding force and motion from the first temporal layer captures how they co-evolve over time, preserving coupled dynamics that separate encoders lose.
  \item We organize active disambiguation beyond passive observability limits around three physical probing primitives---axial unloading, lateral perturbation, and position holding---triggered by observable contact rules. Paired with contact-gated persistent memory, their measured responses remain accessible for control even after contact is released and exits the local observation window.
  \item We combine closed-loop evaluation on five simulated manipulation tasks with a real-to-sim transfer study using 70 Flexiv robot trajectories. We isolate the effect of joint encoding by giving both encoders identical sensor inputs. We then test what a probe reveals by comparing contact responses before and after probing, and whether the policy uses that evidence by swapping stored responses at a fixed observation.
\end{enumerate}

\section{Directly Related Work}
\label{sec:related}

\subsubsection{Force-Aware VLAs} ForceVLA~\cite{yu2025forcevla}, ForceVLA2~\cite{li2026forcevla2}, and TA-VLA~\cite{zhang2025tavla} inject wrist six-axis F/T histories via MoE, prompting, or multi-depth torque fusion. Built on flow-matching VLAs ($\pi_0, \pi_{0.5}$)~\cite{black2024pi0,pi05_2025}, FACT~\cite{paresmorlans2026fact} introduces Logit-Normal scheduling and contact-gated adaRMS, LIFT~\cite{wang2026lift} adds a reactive force expert with causal memory and online DAgger, and AT-VLA~\cite{li2026atvla} injects visuotactile embeddings. Rather than visuotactile imagery or late encoder concatenation, we isolate first-layer \fdx{} coupling under matched 21D inputs and parameter budgets, and fix cross-morphology quantile distortion via group-wise isotropic scaling.

\subsubsection{Dynamics Prediction \& Compliant Control} Extending classical hybrid force--position~\cite{raibert1981hybrid}, impedance~\cite{hogan1985impedance}, and quasi-static assembly~\cite{whitney1982quasistatic} control, ForceFlow~\cite{zhang2026forceflow}, PSR~\cite{li2026psr}, FAWAM~\cite{he2026fawam}, and ForceWAM~\cite{xu2026forcewam} jointly forecast future wrenches and actions, while ForceHarness~\cite{sun2026forceharness} pairs frozen foundation models with analytical estimators. Unlike compliance-output VLAs such as CompVLA~\cite{kim2026compvla} that predict impedance targets, we target policy-input local stiffness perception anchored at contact onset.

\subsubsection{Interactive Excitation \& Memory Readout} Classical interactive perception~\cite{bohg2017interactive} shows controlled perturbations reveal occluded mechanics. Recent memory-augmented VLAs append separate VAE force/state tokens (FM-VLA~\cite{li2026fmvla}) or query passive visuotactile history (CoRA-VTLA~\cite{song2026coravtla}). In contrast, we trigger active probes beyond passive distinguishability limits and causally audit memory readout in the Action Expert via counterfactual erasure and trace swapping.

\begin{figure*}[t]
  \centering
  \includegraphics[width=0.8\textwidth]{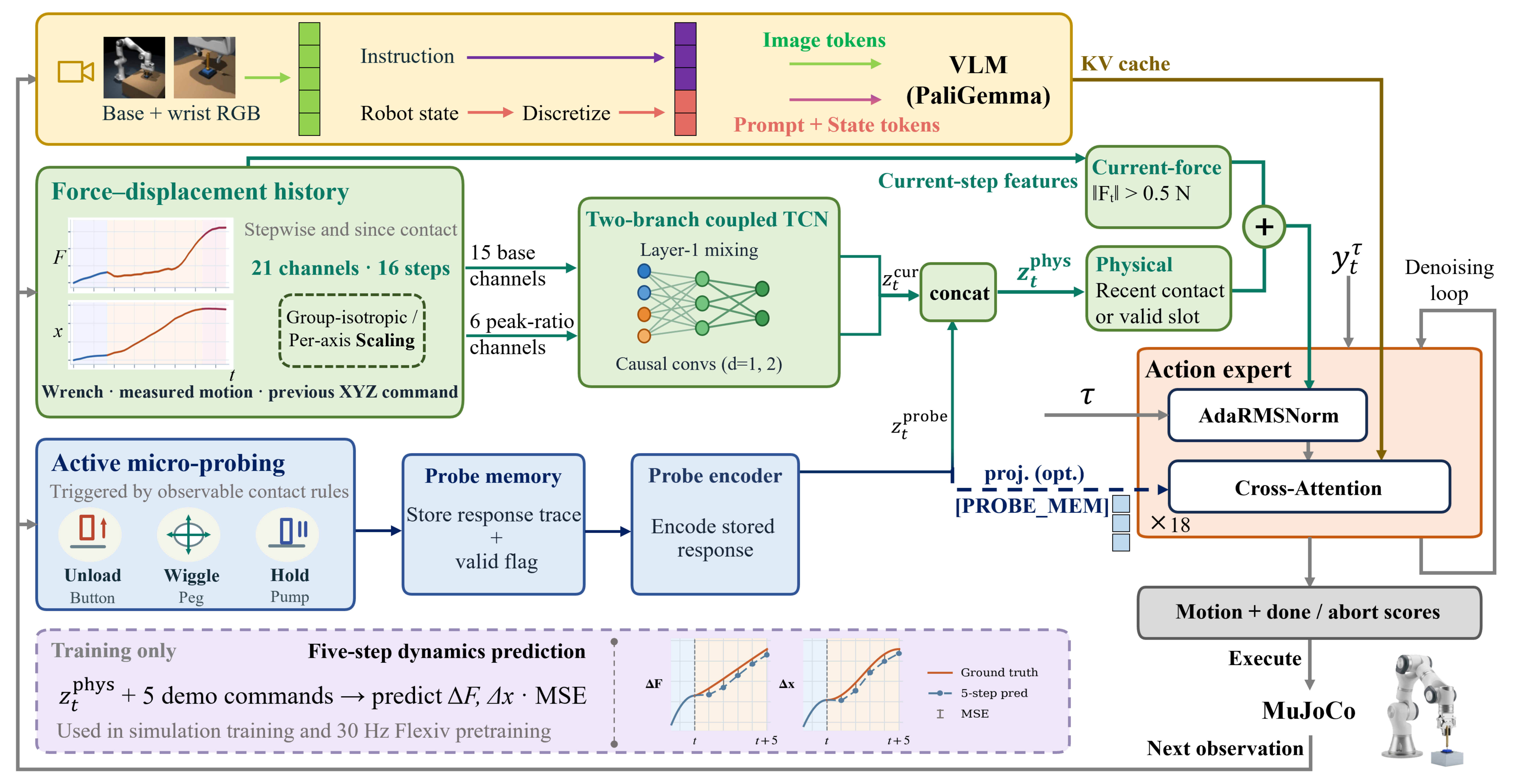}
  \vspace{-8pt}
  \caption{Architecture across experiment arms. PaliGemma encodes images, the instruction, and discretized state into a shared prefix. A two-branch TCN couples force and displacement in its first layer over 16 steps. Observable rules trigger probes whose responses are stored with validity flags. The encoded response joins the history embedding to form $z_t^{\mathrm{phys}}$ and can supply a masked \texttt{[PROBE\_MEM]} token. The action expert sums current-force and physical modulation in adaRMS and generates motion and done/abort scores by flow matching. Five-step dynamics supervision is used in simulation training and 30~Hz Flexiv pretraining.}
  \label{fig:method}
  \vspace{-5pt}
\end{figure*}

\section{Problem Formulation and Research Hypotheses}
\label{sec:problem}
\subsection{Contact under partial observation}
We write the contact-phase policy as $\pi_\theta(a_t, d_t, b_t \mid I_t, \ell, s_t, H_t, M_t)$, mapping camera views $I_t$, instruction $\ell$, proprioception $s_t$, 16-step local wrench--displacement history $H_t$ (Eq.~\eqref{eq:vec21}), and optional post-probe memory $M_t$ to an action chunk $a_t$, completion signal $d_t$, and safety-abort signal $b_t$. We assess passive ambiguity via held-out linear decoding from $H_t$; when passive separability approaches chance, we evaluate post-probe separability and test counterfactual sensitivity by altering $M_t$ at a fixed observation once the probe exits $H_t$.

\subsection{Research hypotheses}

This section formalizes our physical assumptions into five falsifiable hypotheses evaluated in Section~\ref{sec:experiments}.

\noindent\textbf{H1. Measured motion and joint encoding.} Does measured motion improve contact control? Compared with a wrench-based baseline, pairing wrist wrench with measured displacement should improve Button qualification, time in the target force band on Wipe, and Lock success (H1a). Given identical inputs, encoding wrench and displacement together from the first temporal layer should outperform separate encoders on Button and Wipe (H1b).

\noindent\textbf{H2. Short-horizon dynamics.} Does predicting the contact response improve control? Given the next five demonstrated commands, the policy learns to predict changes in force and displacement at each step. Adding this objective should improve Button qualification and increase time in the target force band on in-distribution Wipe trials.

\noindent\textbf{H3. Transfer across tasks.} Does contact experience transfer from Flexiv to simulated wiping? Before fine-tuning, scaling all three axes of each physical vector together should yield lower prediction error on Wipe than scaling each axis separately. With scaling held fixed, pretraining on both force and displacement should improve Wipe force regulation after fine-tuning relative to force-only pretraining, narrowing the gap to training from scratch.

\noindent\textbf{H4. Physical separability.} Can a probe distinguish a stiff handle from a locked one? Both may barely move under a light load. A brief tangential pull should move the stiff handle while leaving the locked one blocked, making the two states easier to distinguish.

\noindent\textbf{H5. Use of the stored response.} Does the stored probe response guide the next decision? Once the probe response leaves the 16-step history, we hold the current observation fixed and keep the memory slot valid. Erasing the stored response or replacing it with one from a different contact state should change the next action or the decision to stop.

\section{Method}
\label{sec:method}

We condition the $\pi_{0.5}$ action expert~\cite{pi05_2025} on a history of wrist wrench and measured motion. When the controller probes a contact, it also stores the response for decisions beyond the local history window (Fig.~\ref{fig:method}).

\subsection{Encoding Force and Displacement During Contact}
\label{sec:method_coupled}

\subsubsection{Contact-relative motion} A small displacement under load can occur both at first contact and after the end effector reaches a stop. Eq.~\eqref{eq:vec21} pairs wrist wrench $(F_t,\tau_t)$ with motion over the latest sampling interval and net displacement since contact onset,
\begin{equation}
\label{eq:vec21}
\begin{aligned}
\Delta x_t^{\text{step}} &= x_t - x_{t-1}, \qquad \Delta x_t^{\text{contact}} = x_t - x_{t_0}, \\
u_t &= \big[F_t,\, \tau_t,\, \Delta x_t^{\text{step}},\, \Delta x_t^{\text{contact}},\, a_{t-1}, \\
    &\qquad \tfrac{F_t}{F_{\text{peak}}},\, \tfrac{\Delta x_t^{\text{contact}}}{\Delta x_{\text{peak}}}\big] \in \mathbb{R}^{21},
\end{aligned}
\end{equation}
where $x_t$ is the measured end-effector position, $t_0$ is the detected onset, and $a_{t-1}$ is the preceding translational command. The final six channels scale force and contact-relative displacement by their recent peak magnitudes, each with a positive lower bound.

\subsubsection{First-layer coupling} A two-branch temporal convolutional network (TCN) takes 16 control steps of history, with samples averaged within each step. One branch processes the first 15 channels of $u_t$ and the other the six peak-normalized channels. In each branch, a pointwise convolution couples force and motion at the same step. Causal convolutions with dilation rates 1 and 2 then track how this relationship evolves. We concatenate the last and time-averaged features of both branches and project them to a contact embedding for adaptive normalization in the action expert~\cite{paresmorlans2026fact}. Sep-Tower uses the same inputs and encodes force and motion separately before fusion.

\subsubsection{Scaling across tasks} Per-axis scaling can amplify small lateral vibrations in axial pressing. For transfer, Eq.~\eqref{eq:iso} uses one scale for all three components of each vector $g\in\{F,\tau,\Delta x^{\mathrm{step}},\Delta x^{\mathrm{contact}}\}$,
\begin{equation}
\label{eq:iso}
\tilde{g} = \frac{g}{s_g + \epsilon}, \quad \frac{\langle \tilde{g}_1, \tilde{g}_2\rangle}{\|\tilde{g}_1\|_2 \|\tilde{g}_2\|_2} = \frac{\langle g_1, g_2\rangle}{\|g_1\|_2 \|g_2\|_2},
\end{equation}
where $s_g$ is estimated from the 99th percentile of training-set magnitudes with a group-specific lower bound and $\epsilon$ is a numerical stabilizer. This scaling preserves the angle between force and motion before componentwise clipping. Button, Pump, and Wipe-Hard in Tables~\ref{tab:comp} and~\ref{tab:ablation} use per-axis scaling. Peg, Lock, and the Flexiv-to-Wipe transfer study (Table~\ref{tab:transfer}) use group-wise scaling. The command-history channels are masked during Flexiv pretraining and available during Wipe fine-tuning.

\subsubsection{Predicting the contact response} Given the physical representation and the next $K=5$ demonstrated translational commands, a training-only head predicts the changes in force and position at each horizon $k$, both relative to step $t$. Eq.~\eqref{eq:loss} combines this objective with flow matching,
\begin{equation}
\label{eq:loss}
\begin{aligned}
\mathcal{L} &= \mathcal{L}_{\text{FM}}\!\big(v_\theta(y_t^\tau, I_t, \ell, s_t, z_t^{\text{phys}}, M_t)\big) + \lambda_{\text{dyn}}\mathcal{L}_{\text{dyn}}, \\
\mathcal{L}_{\text{dyn}} &= \tfrac{1}{K}\textstyle\sum_{k=1}^{K}\|\hat{\delta}_{t+k}(z_t^{\text{phys}}\!,a_{t:t+K-1})\!-\![\Delta\tilde{F}_{t+k},\Delta\tilde{x}_{t+k}]\|_2^2,
\end{aligned}
\end{equation}
where $v_\theta$ predicts the flow velocity of noisy action chunk $y_t^\tau$ at logit-normal time $\tau$ (with done/abort scores), $\hat{\delta}_{t+k}$ predicts the six scaled targets, and $\lambda_{\mathrm{dyn}}$ weights the dynamics loss.

\begin{table}[t]
  \centering
  \caption{Closed-loop results (Btn/Pump qual.\%, Wipe band\%, Peg SR\%, Lock SR\%/dmg); bold: best $72\text{k}$.}
  \label{tab:comp}
  \setlength{\tabcolsep}{2.4pt}
  \renewcommand{\arraystretch}{1.02}
  \footnotesize
  \begin{tabular}{@{}lccccc@{}}
    \toprule
    \textbf{Method} & \textbf{Btn} & \textbf{Pump} & \textbf{Wipe ID/OOD} & \textbf{Peg} & \textbf{Lock} \\
    \midrule
    $\pi_{0.5}$ & 23.3 & 33.3 & 28.9 / 37.6 & 60.0 & 45.0 / 20 \\
    FACT & 22.8 & 66.7 & 50.0 / 48.7 & 65.0 & 65.0 / 2 \\
    ForceFlow & 8.3 & 37.0 & 31.1 / 39.7 & 52.5 & 77.5 / 9 \\
    ForceFlow\textsuperscript{*} & 60.0 & 85.2 & 47.7 / 40.9 & 50.0 & 95.0 / 1 \\
    \textbf{Ours(CoFD)} & \textbf{51.1} & \textbf{81.5} & \textbf{63.7 / 57.1} & \textbf{70.0} & \textbf{85.0 / 1} \\
    \bottomrule
  \end{tabular}
  \par\vspace{2pt}
  \parbox{\columnwidth}{\scriptsize\raggedright \textsuperscript{*}ForceFlow uses $3.2\text{M}$ windows ($44.4\times$). $\pi_{0.5}$ and ForceFlow: seed 42; Ours: Coupled+Dyn (Wipe), Active+Mem (else).}
  \vspace{-5pt}
\end{table}

\begin{table}[t]
  \centering
  \caption{Module ablations at $72\text{k}$ windows (three-seed Button, seed 42 else); bold Lock is zero-damage best.}
  \label{tab:ablation}
  \setlength{\tabcolsep}{2.4pt}
  \renewcommand{\arraystretch}{1.02}
  \footnotesize
  \begin{tabular}{@{}lccccc@{}}
    \toprule
    \textbf{Variant} & \textbf{Btn} & \textbf{Pump} & \textbf{Wipe ID/OOD} & \textbf{Peg} & \textbf{Lock} \\
    \midrule
    FACT & 22.8 & 66.7 & 50.0 / 48.7 & 65.0 & 65.0 / 2 \\
    Sep-Tower & 24.4 & -- & 10.9 / 15.2 & 65.0 & -- \\
    Coupled & 35.0 & 63.0 & 56.8 / \textbf{57.9} & 60.0 & \textbf{82.5 / 0} \\
    Coupled+Dyn & 42.8 & 57.4 & \textbf{63.7} / 57.1 & 57.5 & -- \\
    \textbf{Active+Mem} & \textbf{51.1} & \textbf{81.5} & N/A & \textbf{70.0} & 85.0 / 1 \\
    \bottomrule
  \end{tabular}
  \vspace{-4pt}
\end{table}

\subsection{Active Probing and Persistent Response Memory}
\label{sec:method_active}

\subsubsection{Task-conditioned contact probes} Where passive observations are easily confused (Fig.~\ref{fig:overview}), an outer controller initiates a brief probe from observable rules while the VLA learns to use its response. On Button, axial unloading retracts and holds at $4.8$~N, or after cooldown, to separate detents from jams. On Peg, lateral wiggling triggers after two steps reaching $3.5$~N within $18$~mm of downward travel to expose misalignment. On Pump, position holding freezes the commanded pose at $4.5$~N, and after 16 steps at $4.8$~N, to measure force relaxation. On Lock, a tangential ramp capped at $12.5$~N follows two settling steps.

\subsubsection{Retaining and reading the response} After a probe, the outer controller latches the force--displacement trajectory and marks its memory slot valid. A dedicated probe encoder embeds the stored trace (zeroed when invalid), concatenating it with the local TCN embedding into $z_t^{\mathrm{phys}}$ and optionally projecting it into a memory suffix token (masked when invalid) for attention beyond the 16-step window. Eligible Button examples mask overlapping history steps ($p=0.75$; $p=0$ on Pump and Peg). Counterfactual checks fix the observation while clearing content (Erase-Content), flag and content (Erase-All), or swapping traces (Swap).

\subsubsection{Contact-gated action conditioning} In adaRMS, the action expert sums two gated terms,
\begin{equation}
\gamma_t = c_t\gamma_{\mathrm{cur},t} + \max\!\left(v_t, \max_{j=t-15}^{t} c_j\right)\gamma_{\mathrm{phys},t},
\end{equation}
where $c_t = \mathbf{1}[\|\bar{F}_t\|_2 > 0.5\,\mathrm{N}]$ gates the current-step sensor modulation $\gamma_{\mathrm{cur},t}$ using the step-mean force $\bar{F}_t$, and $v_t \in \{0,1\}$ indicates a valid probe slot. A valid probe thus keeps the physical modulation $\gamma_{\mathrm{phys},t}$ (from $z_t^{\mathrm{phys}}$) active after unloading, even after contact exits the 16-step window.

\section{Experimental Results}
\label{sec:experiments}

\begin{table}[t]
  \centering
  \caption{Button single-tick success (\%) across Normal (Norm.), Detent (Det.), Recoverable (Rec.), Hard-Jam Abort (H-Jam), and Overall (All).}
  \label{tab:button}
  \setlength{\tabcolsep}{2.4pt}
  \renewcommand{\arraystretch}{1.02}
  \footnotesize
  \begin{tabular}{@{}lccccc@{}}
    \toprule
    \textbf{Method} & \textbf{Norm.} & \textbf{Det.} & \textbf{Rec.} & \textbf{H-Jam} & \textbf{All} \\
    \midrule
    FACT & 48.9 & 17.8 & 0.0 & 24.4 & 22.8 \\
    Sep-Tower & 64.4 & 28.9 & 0.0 & 4.4 & 24.4 \\
    Coupled & 73.3 & 40.0 & 0.0 & 26.7 & 35.0 \\
    Coupled+Dyn & 80.0 & \textbf{55.6} & 0.0 & 35.6 & 42.8 \\
    \textbf{Active+Mem} & \textbf{93.3} & 35.6 & \textbf{2.2} & \textbf{73.3} & \textbf{51.1} \\
    \midrule
    $\pi_{0.5}^\dagger$ & 6.7 & 0.0 & 0.0 & 86.7 & 23.3 \\
    Temporal-Force$^\dagger$ & 66.7 & 6.7 & 0.0 & 20.0 & 23.3 \\
    Active$^\dagger$ & 93.3 & 33.3 & 0.0 & 13.3 & 35.0 \\
    \bottomrule
  \end{tabular}
  \par\vspace{2pt}
  \parbox{\columnwidth}{\scriptsize\raggedright Top: 3-seed means (45 ep./regime; Active+Mem masked, $p=0.75$). Bottom ($\dagger$): seed 42 (15 ep./regime) for no-wrench $\pi_{0.5}$, Temporal-Force, and unmasked Active ($p=0$).}
  \vspace{-5pt}
\end{table}

\begin{figure}[t]
  \centering
  \scalebox{1.18}[1.0]{\includegraphics[width=0.6\columnwidth]{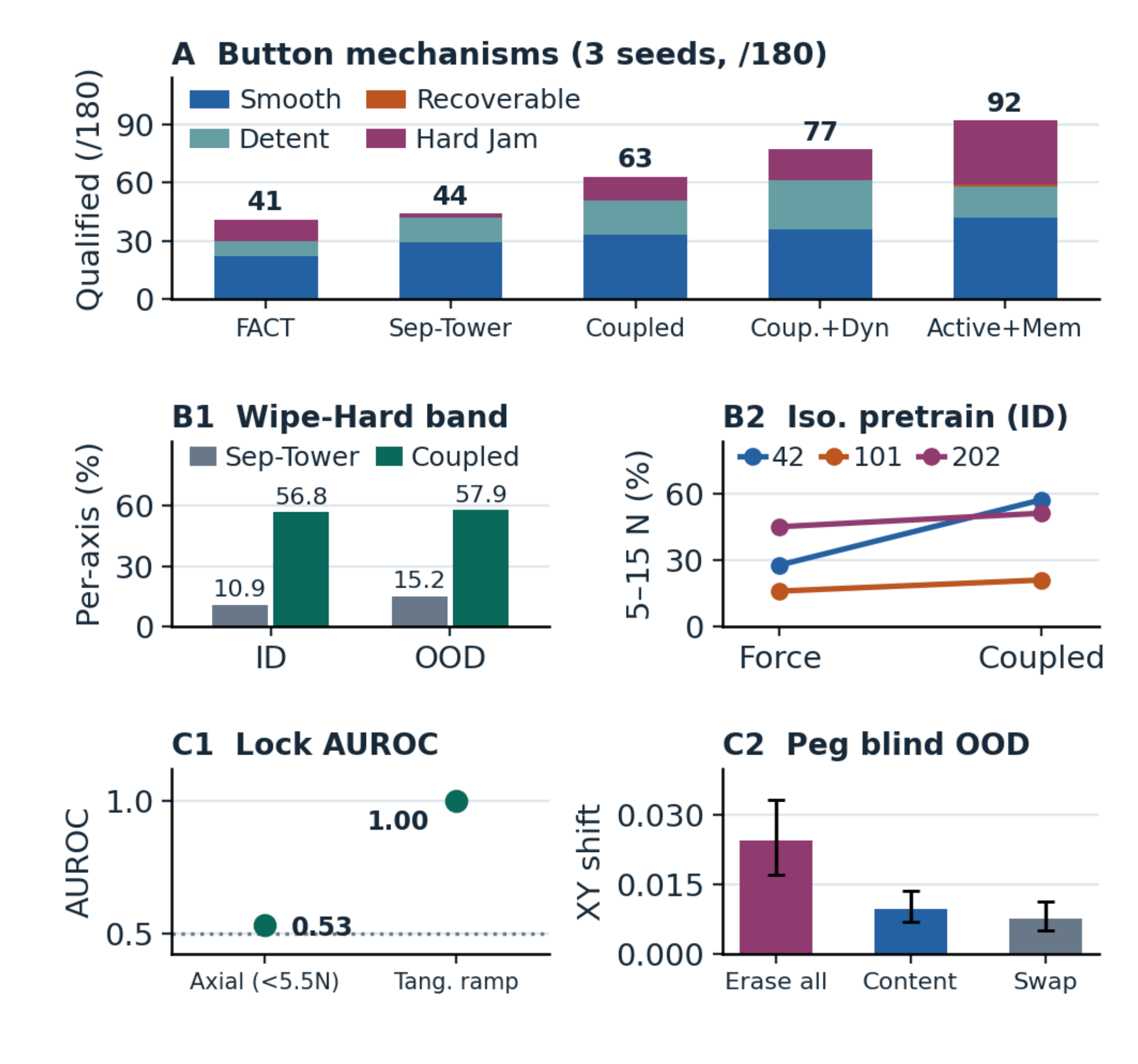}}
  \vspace{-7pt}
  \caption{Diagnostics: \textbf{(A)} three-seed Button qualification, \textbf{(B1)} Wipe-Hard Sep-Tower collapse, \textbf{(B2)} isotropic ID transfer, \textbf{(C1)} Lock AUROC, and \textbf{(C2)} blind OOD Peg action shifts (95\% CI, $n=29$).}
  \label{fig:diagnostics}
  \vspace{-5pt}
\end{figure}

\subsection{Benchmarks and Setup}
\label{sec:setup}

We evaluate closed-loop control on five MuJoCo/robosuite tasks with matched training budgets of $72\text{k}$ windows~\cite{todorov2012mujoco,zhu2020robosuite}. Button uses 180 episodes across three seeds with single-tick scoring. Pump includes 36 feasible and 18 locked trials. Wipe-Hard evaluates regulation within a 5--15~N band over 40 trials across in-distribution (ID) and out-of-distribution (OOD) conditions. We also evaluate 40 ID and 30 OOD Peg insertions and 40 Lock trials. For transfer, we split 70 Flexiv trajectories recorded at 30~Hz from ForceVLA~\cite{yu2025forcevla} into 57 training and 13 validation trajectories before three-seed Wipe-Hard fine-tuning.

\begin{figure}[t]
  \centering
  \scalebox{1.18}[1.0]{\includegraphics[width=0.6\columnwidth]{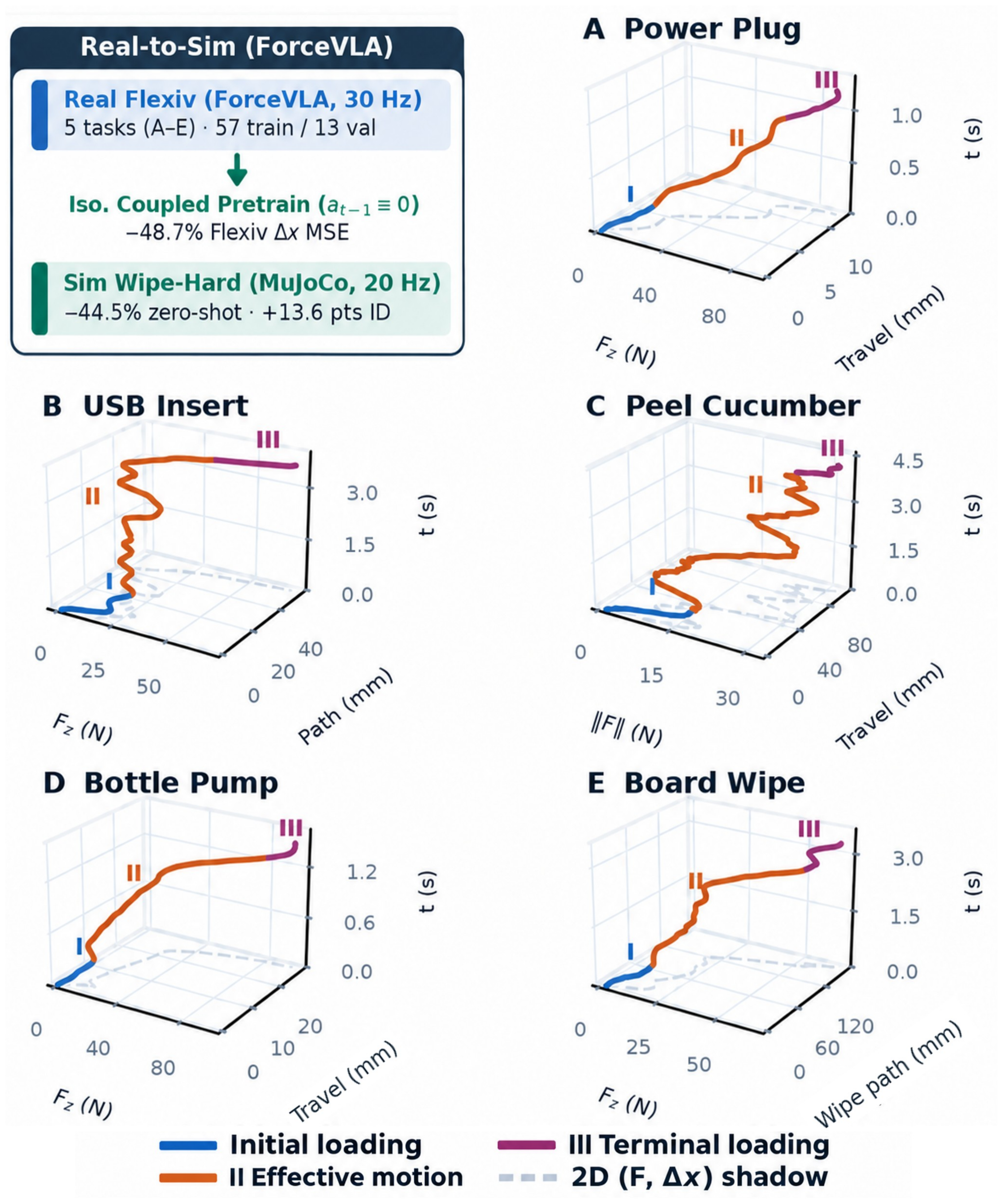}}
  \vspace{-7pt}
  \caption{Real-to-sim transfer (top left) from ForceVLA~\cite{yu2025forcevla} 30~Hz Flexiv tasks and 3D $(F, \Delta x, t)$ trajectories \textbf{(A)}--\textbf{(E)} annotating unprobed regimes \textbf{(I)}--\textbf{(III)} with $(F,\Delta x)$ floor projections.}
  \label{fig:real_flexiv}
  \vspace{-5pt}
\end{figure}

\subsection{Baselines, Contact Representation, and Active Probing}
\label{sec:main_results}

\subsubsection{Comparison with matched-budget baselines}We compare our policy with no-wrench $\pi_{0.5}$ and matched-budget ForceFlow (Table~\ref{tab:comp}). Without wrist wrench, $\pi_{0.5}$ completes only 1/45 feasible Button trials and causes damage in half of the Lock trials. At $72\text{k}$ training windows, our policy outperforms ForceFlow on all five tasks. Its advantage on 3D Wipe-Hard regulation and Peg insertion persists even when ForceFlow\textsuperscript{*} uses $44.4\times$ the training budget.

\subsubsection{Joint encoding, separate encoders, and dynamics loss (H1b and H2)} To isolate the effect of encoding, we give Sep-Tower and Coupled the same 21-channel contact history (Table~\ref{tab:ablation}). Sep-Tower achieves lower validation MSE than FACT, yet loses contact on roughly 85\% of Wipe-Hard steps. First-layer coupling reduces contact loss to approximately 40\% and restores force-band control. On ID trials, peak force exceeds 15~N in 3/20 episodes with Coupled, 8/20 with Sep-Tower, and 12/20 with FACT (Coupled versus FACT, McNemar $p=0.0117$). These results suggest that joint encoding preserves the correspondence between load and motion needed for sustained contact (H1b).

With the encoder fixed, we test the effect of five-step dynamics supervision. Coupled+Dyn improves Button performance and ID Wipe-Hard regulation, with no gain on OOD Wipe-Hard and slightly lower performance on Pump and Peg (H2).

\subsubsection{Displacement coupling and active probing trade-offs (H1a)} We examine Button outcomes by regime to see how coupling and probing affect the decision to keep pressing or abort (Table~\ref{tab:button}, Fig.~\ref{fig:diagnostics}(A)). Across three seeds, Coupled improves qualification by 12.2 percentage points over FACT (H1a) and 10.6 points over Sep-Tower (H1b). It also eliminates damage in the Lock trials (Table~\ref{tab:ablation}).

Sep-Tower, Temporal-Force, and unmasked Active rarely abort hard jams, while no-wrench $\pi_{0.5}^{\dagger}$ often exits early. With Button history masking at $p=0.75$, Active+Mem improves overall qualification over FACT ($p<10^{-5}$) and reduces median peak force from 10.9~N to 7.6~N. Compared with Coupled+Dyn, it exits hard jams safely more often (73.3\% vs.\ 35.6\%), while completing fewer detent presses (35.6\% vs.\ 55.6\%). On Pump and Peg, Active+Mem improves performance with masking disabled ($p=0$).

\subsection{Transfer Across Tasks and Morphologies (H3)}
\label{sec:transfer}

We test whether force--displacement representations learned from real Flexiv demonstrations transfer to simulated Wipe-Hard (H3). The unprobed ForceVLA trajectories show terminal loading as bottle-pump travel levels off and changing force during sustained peeling and wiping (Fig.~\ref{fig:real_flexiv}(C)--(E)).

Isotropic coupled pretraining halves held-out Flexiv displacement MSE (Table~\ref{tab:transfer}(A)). It reduces zero-shot Wipe-Hard MSE by 44.5\% relative to isotropic force-only pretraining and by 24.6\% relative to per-axis coupling. After fine-tuning, force-only pretraining trails training from scratch on every ID seed. Coupled pretraining improves ID force-band occupancy over force-only pretraining by 13.55 percentage points (95\% CI $[+1.06,+28.57]$), bringing it close to training from scratch at this corpus size (Table~\ref{tab:transfer}(B)).

\begin{table}[t]
  \centering
  \caption{Isotropic transfer ($a_{t-1}\equiv 0$ pretrain only): (A) Flexiv five-step MSE ($\times 10^{-2}$); (B) 3-seed Wipe 5--15~N \% (20/cell).}
  \label{tab:transfer}
  \setlength{\tabcolsep}{3.5pt}
  \renewcommand{\arraystretch}{1.01}
  \footnotesize
  \begin{tabular}{@{}lcccc@{}}
    \toprule
    \textbf{A. Pretraining} & \textbf{All} & \textbf{Contact} & \textbf{$\Delta F$} & \textbf{$\Delta x$} \\
    \midrule
    Pretrain-Force   & 3.55 & 4.61 & 2.22 & 4.89 \\
    Pretrain-Coupled & \textbf{2.31} & \textbf{4.08} & \textbf{2.11} & \textbf{2.51} \\
    Rel.\ Change           & \textbf{-35.0\%} & \textbf{-11.5\%} & \textbf{-4.7\%} & \textbf{-48.7\%} \\
    \midrule\midrule
    \textbf{B. Split / Seed} & \textbf{Scratch} & \textbf{Force} & \textbf{Coupled} & \textbf{C$-$F} \\
    \midrule
    ID / 42   & 46.4 & 27.9 & \textbf{57.4} & +29.5 \\
    ID / 101  & \textbf{22.7} & 16.1 & 21.1 & +5.0 \\
    ID / 202  & \textbf{59.2} & 45.2 & 51.3 & +6.1 \\
    \textbf{ID Mean}  & 42.8 & 29.7 & \textbf{43.3} & \textbf{+13.6} \\
    \textbf{OOD Mean} & 41.1 & 37.6 & \textbf{43.8} & \textbf{+6.2} \\
    \bottomrule
  \end{tabular}
  \vspace{-4pt}
\end{table}

\subsection{Passive Limits, Physical Separability, and Readout Audits (H4 and H5)}
\label{sec:audit}

\subsubsection{Physical separability and passive limits (H4)} We test whether probing makes contact states distinguishable when passive responses overlap (H4). On Lock, sub-threshold axial unloading leaves stiff and locked handles near chance, while a 12.5~N tangential pull separates them with AUROC 1.000 and no damage (Fig.~\ref{fig:diagnostics}(C1)). On Button, jam-state AUROC rises from 0.500 before probing to 1.000 afterward.

 Although pump states are separable offline, closed-loop control still depends on holding position and retaining the resulting force-relaxation response (Table~\ref{tab:ablation}).

\subsubsection{Termination and memory readout (H5)} Disabling learned termination in passive Coupled increases the number of Lock trials with damage from 0/40 to 11/40 (p = 0.00098). Capacity-matched policies with and without memory achieve similar Lock success counts (34/40 versus 33/40). On blind OOD Peg, zero-initialized direction gating succeeds on 1/30 trials, compared with 3/30 for continued training.

To test which part of $M_t$ influences the next decision (H5), we compare Erase-All, Erase-Content, and Swap. On locked handles, Erase-All lowers abort probability from 0.9998 to 0.4007. Erase-Content and Swap leave it at 0.9981 and 0.9998, respectively. On blind OOD Peg, the corresponding action shifts are 0.0245, 0.0098, and 0.0077 (Fig.~\ref{fig:diagnostics}(C2)). Although the probe representation carries directional information, removing the entire slot has the largest effect on policy output, consistent with a readout sensitive primarily to slot validity.

\section{Stage-2 Validation Plan and Commitments}
\label{sec:stage2}

In Stage 2, we will test whether joint force–displacement encoding and active probing generalize to closed-loop manipulation on a Franka robot. Additional experiments will assess robustness across training seeds and scaling choices, compare against hybrid force–position and impedance controllers, and isolate the effect of stored probe responses with a validity-only control.

\clearpage
\setlength{\bibsep}{2pt}
{\sloppy
\bibliographystyle{plainnat}
\bibliography{references}
}

\end{document}